\documentclass{bmvc2k}
\usepackage{graphicx}
\usepackage{amsmath}
\usepackage{graphicx}
\usepackage{amsmath}
\usepackage{amssymb}
\usepackage{booktabs}
\usepackage{multirow}
\usepackage[table]{xcolor}
\usepackage{kotex}
\usepackage{pifont} 
\definecolor{best}{RGB}{255, 153, 153}
\definecolor{second}{RGB}{173,216,230}
\definecolor{third}{RGB}{255,255,153}

\title{EA-IID: Exposure-Aware Intrinsic Image Decomposition for Exposure Correction}

\addauthor{Hyunjun Koh\textsuperscript{*}}{perioe2025@gmail.com}{1}
\addauthor{Hyunseo Koh\textsuperscript{*}}{por1329@gmail.com}{1}
\addauthor{Heewon Kim}{hwkim@ssu.ac.kr}{1}

\addinstitution{
Soongsil University\\
Seoul, Republic of Korea
}
\runninghead{Koh \bmvaEtAl}{EA-IID: Exposure-Aware Intrinsic Decomposition}

\begin{document}

\maketitle

{\let\thefootnote\relax\footnotetext{* Equal contribution.}}

\begin{abstract}
Exposure correction aims to recover well-exposed images from under- or over-exposed inputs.
Most existing methods directly learn an RGB-to-RGB mapping without explicitly separating exposure-invariant scene properties from exposure-dependent appearance.
We revisit exposure correction from the perspective of intrinsic image decomposition and propose Exposure-Aware Intrinsic Image Decomposition (EA-IID), which explicitly separates exposure-invariant albedo from exposure-dependent shading.
EA-IID enforces consistent albedo across different exposures of the same scene and calibrates the corresponding shading to reconstruct a canonical exposure.
%
Since ground-truth albedo is unavailable for real scenes, we use pseudo-albedo estimates from a pretrained intrinsic decomposition model with uncertainty-aware supervision, together with cross-exposure consistency regularization.
Experiments on intrinsic decomposition and exposure-correction benchmarks show that EA-IID produces more consistent albedo across exposure levels while achieving state-of-the-art exposure-correction performance.
The project page is available at \url{https://hyunjun-koh.github.io/EA-IID/}.
\end{abstract}
\begin{figure}[t!]
    \centering
    \includegraphics[width=\linewidth]{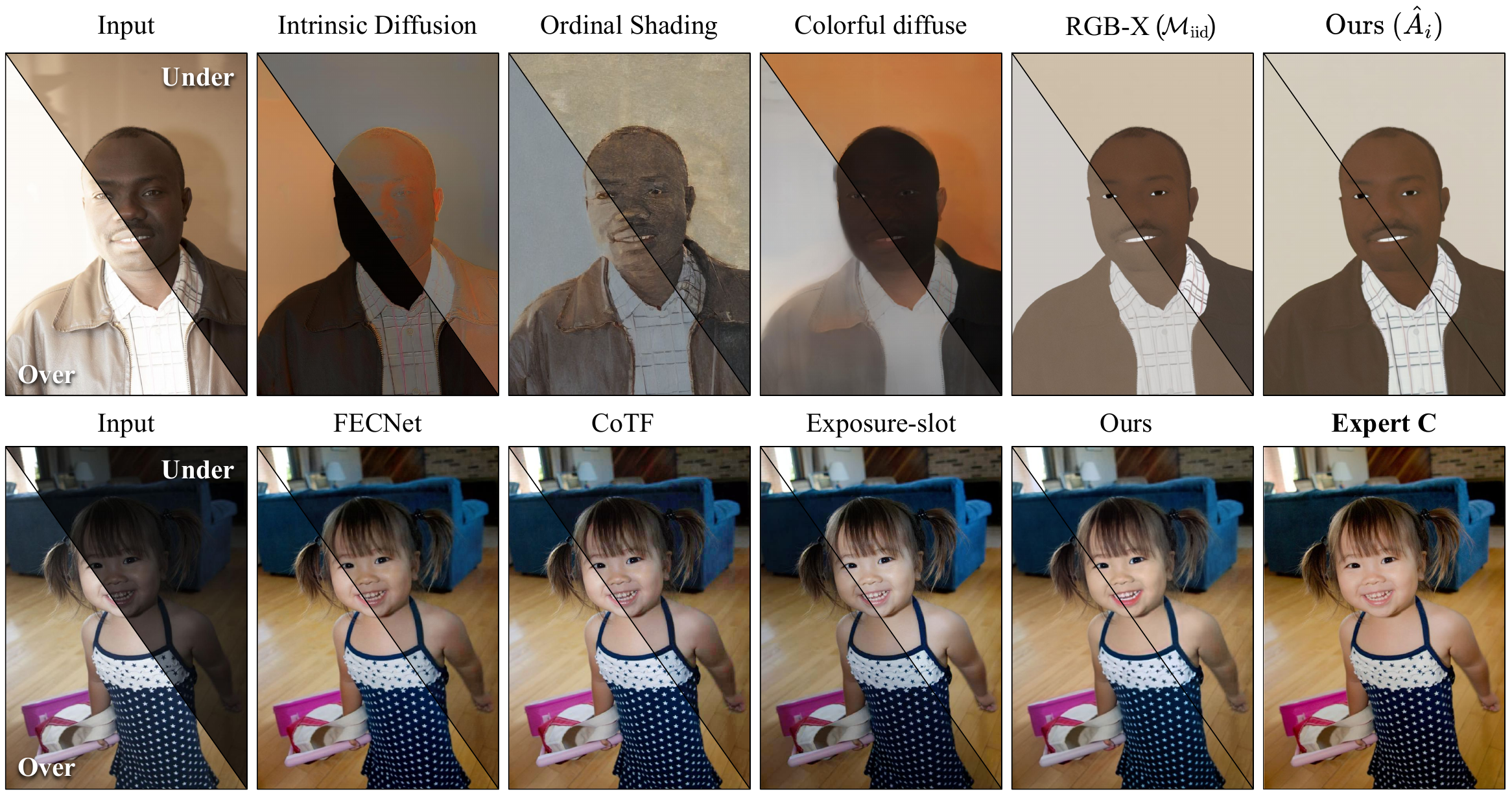}
    \caption{\textbf{Intrinsic decomposition and exposure correction across exposure variations.}
    (Top) Albedo estimates produced by existing intrinsic decomposition methods vary noticeably with input exposure, whereas EA-IID produces more consistent albedo across exposure levels.
    (Bottom) EA-IID achieves stable exposure correction under both under- and over-exposed conditions, producing results closer to expert-retouched references.}
    \label{fig:teaser}
\end{figure}

\section{Introduction}
\label{sec:intro}
Exposure correction aims to restore a well-exposed image from an under- or over-exposed input.
Recent learning-based methods~\cite{huang2022exposure,huang2022deep,wang2023decoupling} typically formulate exposure correction as a direct RGB-to-RGB restoration from an incorrectly exposed image to a well-exposed target image.
However, RGB-space supervision alone does not explicitly distinguish scene properties that should remain unchanged from exposure-dependent appearance that should be corrected.
Despite nonlinear transformations introduced by real camera pipelines, the underlying surface reflectance of a fixed scene should remain unchanged across exposures.

This observation motivates an explicit separation between exposure-invariant scene reflectance and exposure-dependent photometric variation.
We realize this separation through Intrinsic Image Decomposition (IID)~\cite{baslamisli2018cnn,fan2018revisiting,janner2017self}, which factorizes an image into albedo and shading as $I = A \!\cdot\! S'$, where $S'$ denotes linear-domain shading.
In the standard intrinsic formulation, albedo represents surface reflectance, while shading accounts for illumination-induced appearance variations.
In our formulation, shading additionally models the exposure-dependent variation required to reconstruct a canonical target image.

However, existing IID models are not necessarily invariant to exposure changes, as illustrated in Figure~\ref{fig:teaser}.
When the same scene is observed at different exposure levels, recent IID methods~\cite{careaga2023intrinsic,careaga2024colorful,luo2024intrinsicdiffusion,Zeng_2024} often produce noticeably different albedo estimates.
If albedo itself varies with exposure, it cannot serve as a stable scene representation for exposure correction.
Learning such exposure-invariant albedo from real images is challenging because IID is inherently ill-posed, ground-truth reflectance is rarely available, and nonlinear camera operations such as clipping, tone mapping, and color processing can alter the RGB appearance of the same surface across exposures.

Motivated by these observations, we reformulate exposure correction as exposure-aware IID, where albedo is encouraged to remain consistent across exposure brackets while shading models the exposure-dependent correction toward a canonical target image.
Based on this formulation, we propose \textbf{Exposure-Aware Intrinsic Image Decomposition (EA-IID)}.
During training, EA-IID uses bracketed multi-exposure observations of the same scene to enforce cross-exposure albedo consistency, together with uncertainty-aware pseudo-albedo supervision.
Although training exploits multiple exposure brackets, EA-IID requires only a single input image at inference time.

The main contributions of this work are as follows:
\begin{itemize}





    \item We reformulate exposure correction as an exposure-aware intrinsic decomposition problem, explicitly separating exposure-invariant albedo from exposure-dependent shading.

    \item We propose the Exposure-Invariant Albedo Module (EIAM), which learns consistent albedo representations across exposure variations using uncertainty-aware pseudo-albedo supervision and cross-exposure consistency, without requiring ground-truth albedo annotations.

    \item We introduce the Exposure-Calibrated Shading Module (ECSM), which calibrates exposure-dependent shading in the log domain through complementary global and local branches.

    \item Experiments on intrinsic decomposition and exposure correction benchmarks demonstrate that EA-IID improves albedo consistency across exposure levels while achieving state-of-the-art single-image exposure correction performance.
    
\end{itemize}

\section{Related Work}
\label{sec:related}

\subsection{Intrinsic Image Decomposition}
\paragraph{Learning-based Intrinsic Image Decomposition.}
Classical IID methods~\cite{land1977retinex,grosse2009ground,levin2004colorization,barron2014shape,chen2013simple} rely on hand-crafted priors and optimization schemes, including Retinex-based assumptions, sparse or piecewise-constant albedo priors, and log-domain shading formulations.
Learning-based approaches instead estimate intrinsic components directly from data~\cite{narihira2015direct}, leveraging synthetic ground truth, weak/self-supervision exploiting temporal and exposure consistency~\cite{li2018learning}, and unsupervised training on exposure-varying sequences~\cite{lettry2018unsupervised}.
Recently, diffusion-based generative priors have been introduced, including text-conditioned Intrinsic Diffusion~\cite{luo2024intrinsicdiffusion} and RGB-X~\cite{Zeng_2024}, which leverage multi-view consistency to improve generalization.
Beyond generative priors, Ordinal Shading~\cite{careaga2023intrinsic} regresses globally consistent shading while preserving local boundaries through ordinal relation learning, and Colorful Intrinsics~\cite{careaga2024colorful} extends to RGB diffuse shading and adds a residual term for non-diffuse effects, thereby improving robustness.
%
Exposure variation, however, has received relatively limited attention in learning-based IID.
Since exposure directly alters pixel intensities, models trained without cross-exposure constraints may encode exposure-dependent appearance into the estimated albedo, leading to inconsistent albedo predictions across exposure levels.
This limits robustness when applied to real-world images captured under diverse exposure conditions.
\paragraph{Ambiguity of Albedo under Varying Exposures.} Early efforts constructed physically consistent albedo–shading ground truth (GT) by capturing real objects under controlled lighting and separating albedo and shading components~\cite{grosse2009ground}, but such approaches are infeasible to scale. As a result, alternative supervision strategies have been adopted: IIW~\cite{bell2014intrinsic} provides pairwise relative reflectance (albedo) annotations, and SAW~\cite{kovacs2017shading} offers local shading cues. To compensate for the limitations of weak supervision, synthetic datasets such as Sintel~\cite{narihira2015direct} and CGIntrinsics~\cite{li2018cgintrinsics} provide paired albedo and shading maps and have been used for hybrid training or pretraining, in combination with IIW and SAW~\cite{bell2014intrinsic,kovacs2017shading}. In these synthetic datasets, albedo is typically rendered or manually specified, which provides clean supervision but lacks the complexity and exposure variability of real-world scenes. Despite these advances, scale ambiguity~\cite{bousseau2009user}, non-Lambertian effects, indirect/interreflections, and complex light–geometry interactions~\cite{garces2022survey,shi2017learning} still make it challenging to obtain large-scale, physically consistent and exposure-invariant albedo–shading ground truth for real-world scenes.

\subsection{Exposure Correction}
Classical exposure correction relied on predefined mappings such as tone curves, gamma, and histogram adjustment~\cite{reinhard2023photographic,poynton1998rehabilitation,pizer1987adaptive,zuiderveld1994contrast}.
With the availability of multi-exposure benchmarks such as SICE~\cite{Cai2018deep} and MSEC~\cite{afifi2021learning}, paired supervised approaches~\cite{huang2022deep,eyiokur2022exposure} have become a standard paradigm for mapping incorrectly exposed inputs to well-exposed targets.
Subsequent methods improve this regression paradigm by incorporating additional exposure-aware representations and structural priors: \emph{learnable exposure-aware tokens} via prompt- or slot-based representations~\cite{potlapalli2023promptir,jung2025exposure};
\emph{frequency-domain cues} that disentangle lightness and structure in the Fourier domain~\cite{huang2022deep};
\emph{spatial regional structure} with explicit consistency regularizers across over-/under-exposed regions of the same image~\cite{liu2024recnet}; and the \emph{color statistics} of exposure errors, addressed via opposing color-shift correction~\cite{li2024color} or efficient 3D LUT--based transformations~\cite{li2024cotf}.
Despite these advances, most methods still optimize exposure correction primarily in RGB space without explicitly constraining exposure-invariant scene reflectance. Consequently, preserving consistent scene appearance across large exposure changes remains challenging.

\section{Method}
\label{sec:method}

\subsection{Overview}
\label{sec:overview}
\begin{figure}[t!]
    \centering
    \includegraphics[width=\linewidth]{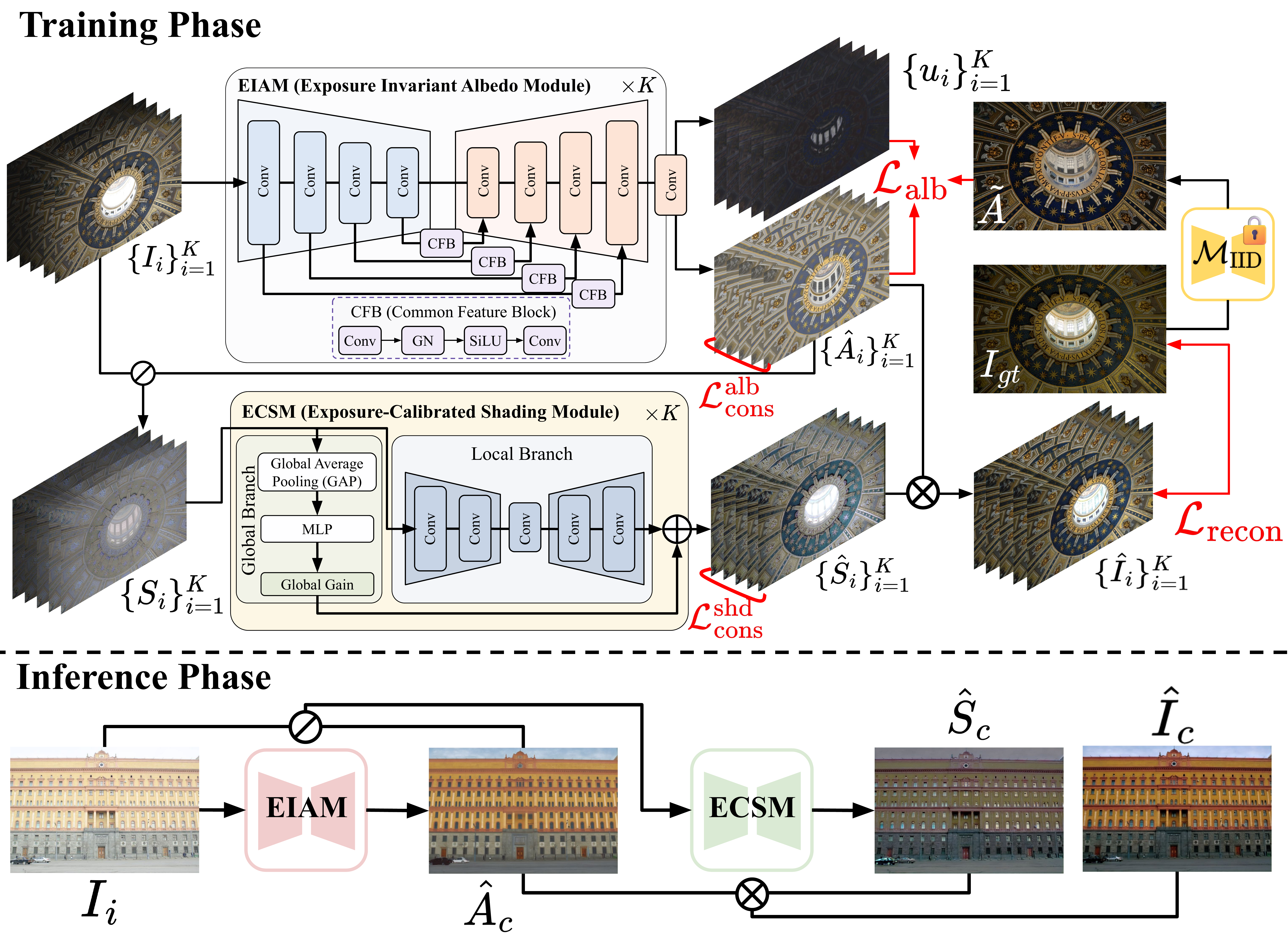}
    \caption{
    \textbf{Overview of the proposed EA-IID framework.}
    During training, the EIAM jointly processes all exposure brackets of the same scene to predict an exposure-invariant albedo, and the ECSM estimates a residual shading to reconstruct the canonical target image.
    At inference time, the model takes a single image as input and produces robust exposure correction via intrinsic decomposition.}
    \label{fig:Overview}
    \vspace{-1em}
\end{figure}

As illustrated in Figure~\ref{fig:Overview}, the proposed \textbf{EA-IID} consists of the Exposure-Invariant Albedo Module~(EIAM, Sec.~\ref{sec:albedo}) and the Exposure-Calibrated Shading Module (ECSM, Sec.~\ref{sec:shading}), following the multiplicative intrinsic image formulation:
\begin{equation}
  I = A \cdot \exp(S),
  \label{eq:iid}
\end{equation}
where $S$ denotes shading in the log domain. 
In an idealized linear image formation model, changes in exposure scale image intensity multiplicatively; representing shading in the log domain therefore converts this effect into an additive shift.
This is consistent with the standard decomposition $I = A \cdot S'$ introduced in Sec.~\ref{sec:intro}, where $S' = \exp(S)$.

\paragraph{Training Phase.}
For each scene, we use as input a bracketed burst $\{I_i\}_{i=1}^{K}$ captured under different exposures, together with a single canonical image $I_{gt}$.
To enable cross-exposure consistency learning, all exposure brackets of a given scene are grouped into a single training batch, so that the model jointly processes multiple exposure variants of the same scene within each forward pass.
Since the training datasets do not provide ground-truth albedo, we apply a pretrained intrinsic decomposition model ($\mathcal{M}_{iid}$)~\cite{Zeng_2024} to $I_{gt}$ to obtain a pseudo-albedo $\tilde{A}$ as a supervisory signal.
EIAM predicts an albedo $\hat{A}_i$ for each exposure and is trained to make these predictions consistent across exposure brackets. ECSM then takes the initial log-shading $\log I_i - \log \hat{A}_i$ and predicts a residual $\Delta S_i$, yielding calibrated shading $\hat{S}_i$ for reconstructing $I_{gt}$.

\paragraph{Inference Phase.}
At inference time, our model operates on a single input image.
EIAM first predicts the albedo $\hat{A}$, and ECSM then estimates calibrated shading $\hat{S}$, from which the final restored image is reconstructed as in Eq.~\eqref{eq:iid}.
Thus, although training relies on multi-exposure supervision, inference requires only a single image.

\subsection{Exposure-Invariant Albedo Module (EIAM)}
\label{sec:albedo}
For a bracketed scene, all exposure variants share the same underlying scene reflectance and should therefore yield consistent albedo estimates.
In conventional encoder-decoder architectures, exposure-dependent appearance cues can propagate through skip connections and become entangled with albedo prediction, making such consistency difficult to achieve.
We propose the \textit{Exposure-Invariant Albedo Module (EIAM)}, which replaces raw skip features with exposure-consistent representations generated by a Common Feature Block (CFB).
The CFB aggregates encoder features across exposure brackets to construct exposure-consistent skip representations for the decoder.
This design suppresses exposure leakage while preserving reflectance cues necessary for albedo estimation.
For a set of bracketed images $\{I_i\}_{i=1}^{K}$, the albedo branch predicts an exposure-invariant albedo and its uncertainty:
\begin{equation}
    [\hat{A}_i,\ \log u_i] = \mathrm{EIAM}(I_i;\{I_k\}_{k=1}^{K}),
\end{equation}
where $\hat{A}_i \in \mathbb{R}^{3 \times H \times W}$ denotes the predicted albedo, and $\log u_i \in \mathbb{R}^{3 \times H \times W}$ denotes the per-channel log-uncertainty map.

To enforce cross-exposure consistency, we penalize discrepancies among albedo predictions from the same bracketed scene:
\begin{equation}
    \hat{A}_i \approx \hat{A}_j,
    \qquad
    \forall i,j \in \{1,\dots,K\},
\end{equation}
where $i$ and $j$ denote indices of different exposure brackets within the same scene.
We further employ a shared pseudo-albedo prior $\tilde{A}$, computed once per scene from the canonical exposure image using a pretrained intrinsic image decomposition model~\cite{Zeng_2024}.
This shared prior supervises all exposure brackets of the same scene, stabilizing optimization without introducing exposure-specific albedo targets.
%
Because pseudo-albedo estimates are imperfect and may contain spatially and channel-wise errors, the final $1\times1$ convolution predicts three albedo channels together with three corresponding uncertainty channels, allowing the albedo loss to down-weight unreliable pseudo-supervision independently for each color channel.
Finally, when reconstructing the corrected image through the shading pathway, we detach the albedo prediction to prevent reconstruction gradients from directly updating the albedo decoder.
This design encourages the albedo branch to focus on learning exposure-invariant albedo representations rather than reconstruction-driven shortcuts.

\subsection{Exposure-Calibrated Shading Module (ECSM)}
\label{sec:shading}
The EIAM is trained such that $\hat{A}_i$ becomes an exposure-invariant albedo representation.
Given an exposure-consistent albedo estimate, we compute the input-dependent log-shading as
\begin{equation}
S_i = \log I_i - \log \hat{A}_i.
\end{equation}
The log-domain formulation converts multiplicative exposure changes into additive shifts, allowing the exposure correction to be modeled as a residual prediction problem.
Building on this, we propose the \textit{Exposure-Calibrated Shading Module (ECSM)}, consisting of a Global Branch and a Local Branch.
The ECSM predicts a residual shading term $\Delta S_i$ for each input $S_i$, and the corrected shading is defined as:
\begin{equation}
\hat{S}_i = S_i + \Delta S_i.
\label{eq:log_shading}
\end{equation}

\paragraph{Global branch.}
The Global Branch (GB) models a spatially invariant correction for global color and exposure bias in $S_i$.
Specifically, Global Average Pooling (GAP) averages out the spatial dimensions to obtain global channel statistics, and an MLP predicts a channel-wise global correction vector, which is then broadcast over all spatial locations.

\paragraph{Local branch.}
While the Global Branch accounts for spatially invariant bias, the Local Branch (LB) predicts spatially varying shading residuals from $S_i$.
We use an encoder-decoder network to predict a spatially varying local residual from $S_i$.
The final residual is defined as the sum of the global and local residuals:
\begin{equation}
\Delta S_i = GB(S_i) + LB(S_i),
\end{equation}
where $\Delta S_i$ is the residual correction for the $i$-th exposure shading map, $GB(\cdot)$ and $LB(\cdot)$ denote the Global and Local Branch, respectively.
\noindent The reconstructed images are then computed as:
\begin{equation}
\hat{I}_i = \hat{A}_i \cdot \exp(\hat{S}_i),
\end{equation}
where $\hat{S}_i$ is as defined in Eq.~\eqref{eq:log_shading}.

\subsection{Loss Functions}
\label{sec:loss}

\paragraph{Total loss.}
The total loss combines four terms:
\begin{equation}
  \mathcal{L}
  \;=\;
  \lambda_{\text{recon}}\,\mathcal{L}_{\text{recon}}
  + \lambda_{\text{alb}} \,\mathcal{L}_{\text{alb}}
  + \lambda_{\mathrm{alb}}^{\mathrm{cons}}\,\mathcal{L}_{\mathrm{alb}}^{\mathrm{cons}}
  + \lambda_{\mathrm{shd}}^{\mathrm{cons}}\,\mathcal{L}_{\mathrm{shd}}^{\mathrm{cons}}.
  \label{eq:total}
\end{equation}
Since $\tilde{A}$ is a pseudo-label rather than a true albedo ground truth, we set $\lambda_{\text{alb}}$ to a small value so that $\mathcal{L}_{\text{alb}}$ acts as a regularizer keeping the
prediction close to the pseudo-anchor $\tilde{A}$, while the pseudo-albedo term acts as a weak anchor, while reconstruction and cross-exposure consistency provide the primary training signals.

\paragraph{Albedo loss with aleatoric uncertainty.}
EIAM is supervised against the pseudo-anchor $\tilde{A}$ via a per-pixel, per-channel Laplacian negative log-likelihood:
\begin{equation}
  \mathcal{L}_{\text{alb}}
  = \mathbb{E}\!\left[\,
        \frac{\bigl|\hat{A}_i - \tilde{A}\bigr|}{u_i}
        \;+\; \alpha\,\log u_i
    \right],
  \label{eq:nll}
\end{equation}
where $\log u_i \in \mathbb{R}^{3\times H\times W}$ is the per-channel, per-pixel log-uncertainty predicted by the EIAM, and $u_i = \exp(\log u_i)$ is the corresponding scale (not variance) of the Laplacian observation model.
The coefficient $\alpha$ weights the $\log u_i$ regularizer that prevents $u_i$ from growing unboundedly; with $\alpha = 1$, Eq.~\eqref{eq:nll} reduces to the exact Laplacian negative log-likelihood.
Since $\log u_i$ is predicted independently per colour channel, the network can down-weight a saturated channel without suppressing contributions from the remaining channels at the same pixel.

\paragraph{Intrinsic consistency regularization.}
To promote coherent intrinsic decomposition across exposure variations, pairwise consistency is enforced between intrinsic predictions obtained from different exposure brackets:
\begin{equation}
\mathcal{L}^{\mathrm{cons}}(X)
=
\frac{2}{K(K-1)}
\sum_{i<j}
\left\lVert
X_i - X_j
\right\rVert_1 ,
\label{eq:generic_cons}
\end{equation}
where $X \in \{\hat{A}, \hat{S}\}$ denotes the predicted albedo and log-shading components, respectively.
The consistency loss is independently computed for each component, such that $\mathcal{L}_{\mathrm{alb}}^{\mathrm{cons}} = \mathcal{L}_{\mathrm{cons}}(\hat{A})$ and $\mathcal{L}_{\mathrm{shd}}^{\mathrm{cons}} = \mathcal{L}_{\mathrm{cons}}(\hat{S})$.

\paragraph{Reconstruction loss.}
The reconstruction $\hat{I}_i = \hat{A}_i \cdot \exp(\hat{S}_i)$ is supervised to match the target image for all exposure indices $i$:
\begin{equation}
  \mathcal{L}_{\text{recon}}
  = \frac{1}{K}\sum_{i=1}^{K}
       \bigl\lVert \hat{I}_i - I_{gt} \bigr\rVert_1.
  \label{eq:lrecon}
\end{equation}
%
%
Since $\hat{A}_i$ is detached during reconstruction (Sec.~\ref{sec:albedo}), $\mathcal{L}_{\text{recon}}$ trains the ECSM to predict $\Delta S_i$ such that the calibrated shading $\hat S_i$ reconstructs the canonical target $I_{gt}$.

\section{Experiments}
\label{sec:experiments}

\subsection{Experimental Setup}
\label{sec:setup}

\paragraph{Datasets.}
We train and evaluate exposure correction on two multi-exposure datasets, MSEC and SICE, and additionally evaluate albedo estimation on MAW.
Multi-Scale Exposure Correction (MSEC)~\cite{afifi2021learning} is a large-scale exposure correction dataset containing bracketed exposure sequences paired with expert-retouched reference images. Following common practice, we use the expert-C retouched image as the target $I_{gt}$.
Each scene consists of $K=5$ brackets corresponding to EV $\{-1.5,-1.0,0,+1.0,+1.5\}$.
For Single Image Contrast Enhancement (SICE)~\cite{Cai2018deep}, a multi-exposure dataset, we use $K=2$ exposure images per scene and take the medium-exposure image as the target, following the protocol of FECNet~\cite{huang2022deep},
%
For intrinsic decomposition evaluation, we additionally use the MAW dataset~\cite{wu2023measured}, which provides ground-truth albedo annotations for real-world scenes.
Since MAW contains only single-exposure images, we construct exposure-variant observations by systematically varying the exposure levels of the input images.

\paragraph{Experimental setup.}
We train the model with Adam ($\beta_1=0.9$, $\beta_2=0.99$) using $256\times256$ image patches.
The learning rate was set to $2 \times 10^{-4}$, and training was conducted for 500 epochs. 
Detailed information on batch construction and the number of images processed per forward pass is provided in the supplementary material.

\paragraph{Evaluation metrics.}
Exposure correction quality is evaluated using Peak Signal-to-Noise Ratio (PSNR), Structural Similarity Index (SSIM), and Learned Perceptual Image Patch Similarity (LPIPS).
Additionally, to assess the quality of the predicted intrinsic decomposition, we report two metrics on standard benchmarks.
Weighted Human Disagreement Rate (WHDR)~\cite{bell14intrinsic} measures agreement between predicted relative reflectance and human pairwise reflectance judgments, while Scale-invariant Mean Squared Error (Si-MSE)~\cite{wu2023measured} evaluates the similarity between the predicted albedo and the ground-truth reflectance while accounting for scale ambiguity.

\paragraph{Comparison Methods.}
We compare against both intrinsic image decomposition and exposure correction methods.
For intrinsic image decomposition, we compare against Colorful Diffuse~\cite{careagaColorful}, Ordinal Shading~\cite{careagaIntrinsic}, Intrinsic Diffusion~\cite{luo2024intrinsicdiffusion}, and RGB-X~\cite{Zeng_2024}.
For exposure correction, we compare against state-of-the-art methods 
including LCDPNet~\cite{wang2022lcdp}, ENC~\cite{huang2022exposure}, DA~\cite{wang2023decoupling}, ECLNet~\cite{huang2022exposure}, FECNet~\cite{huang2022deep}, CSEC~\cite{li2024color}, Exposure-Slot~\cite{jung2025exposure}, CoTF~\cite{li2024cotf}, RECNet~\cite{liu2024recnet}.
\begin{figure*}[t!]
    \centering
    \includegraphics[width=\linewidth]{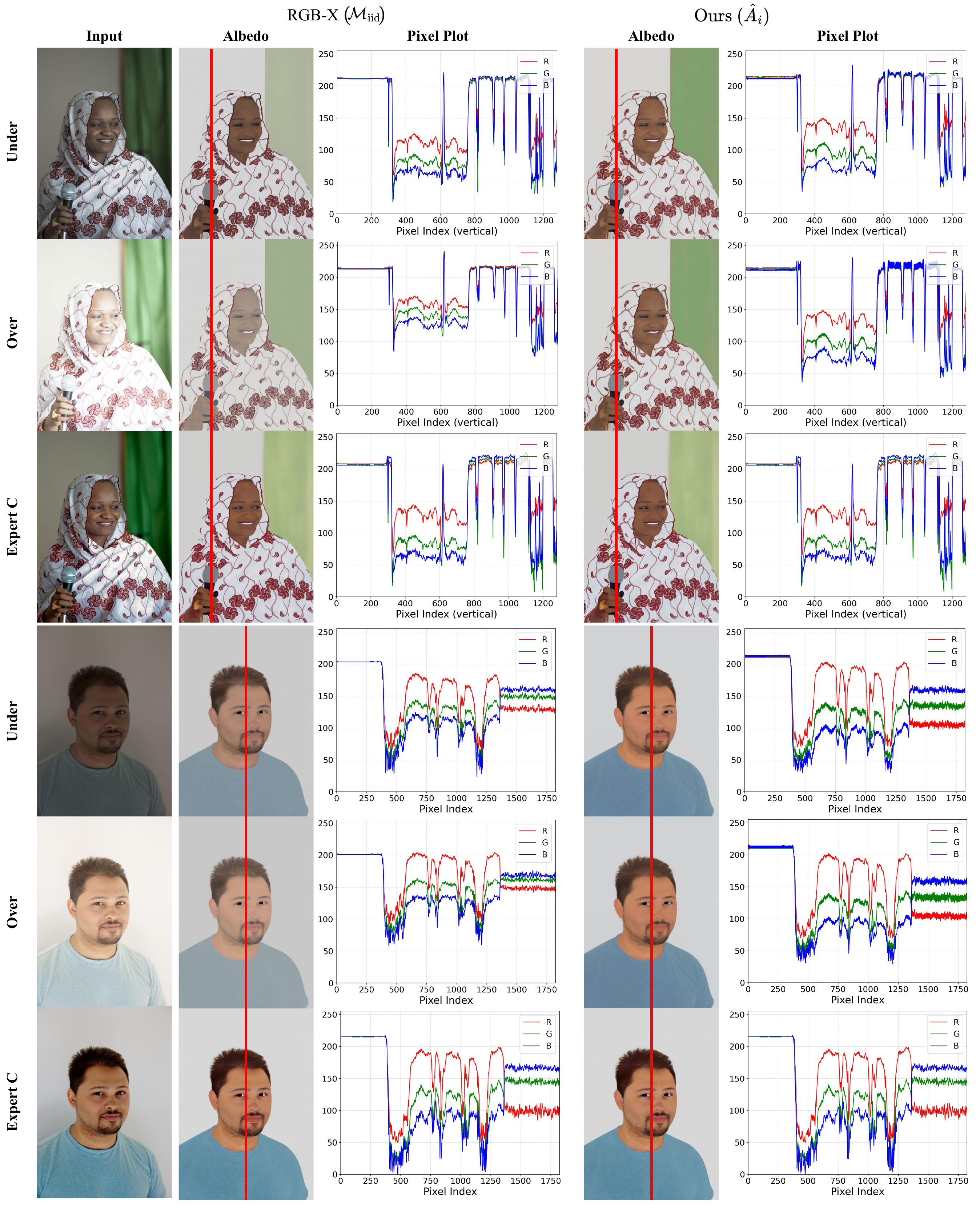}
    \caption{\textbf{Exposure-invariant albedo consistency analysis.}
    Comparison of estimated albedo and pixel-wise RGB values sampled along the red scanline under varying exposure levels.
    }
    \label{fig:albedo_pixel_value}
\end{figure*}
\begin{figure*}[t!]
    \centering
    \includegraphics[width=\linewidth]{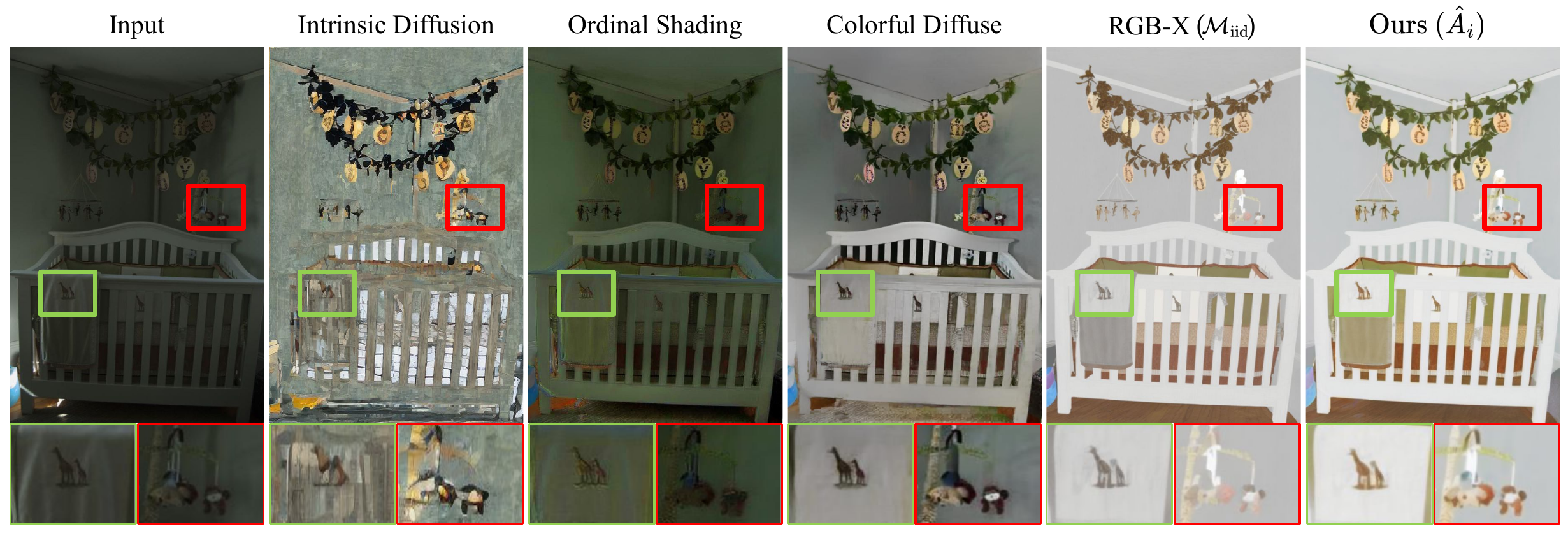}
    \caption{\textbf{Albedo quality analysis.}
    Visual comparison of estimated albedo results under diverse exposure conditions.
    Compared with previous methods, the proposed model produces cleaner and more consistent albedo estimates, with reduced shading leakage and better preservation of object appearance.
    }
    \label{fig:MSEC_albedo}
\end{figure*}
\begin{figure*}[t!]
    \centering
    \includegraphics[width=\linewidth]{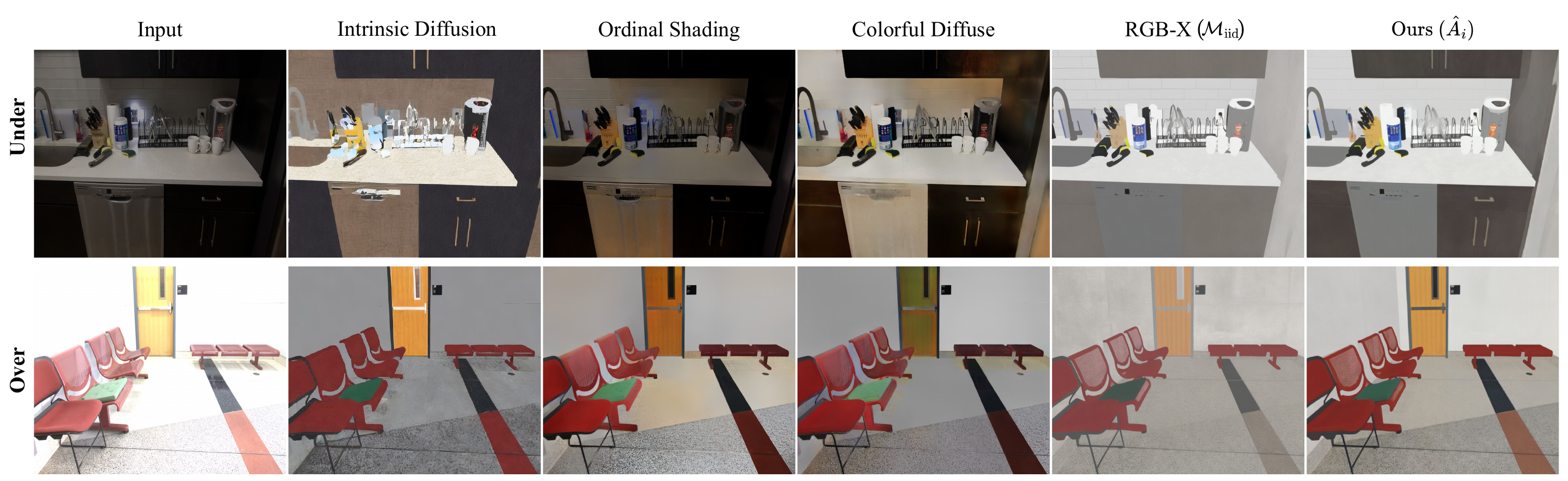}
    \caption{\textbf{Albedo estimation under synthetically generated exposure variations on the MAW dataset.}
    Compared with previous methods, the proposed EA-IID produces more consistent and exposure-robust albedo representations under under- and over-exposed conditions.}
    \label{fig:MAW_vis}
\end{figure*}
\begin{table}[h!]
\centering
\caption{\textbf{Quantitative comparison of albedo estimation on the MAW 
dataset~\cite{wu2023measured}.} WHDR and Si-MSE ($\times 10^{-2}$) are 
reported for under-exposed (Under), over-exposed (Over), and their average 
(Avg.) conditions. Lower is better for both metrics. 
{\color{red}{Red}} and {\color{blue}blue} indicate the best 
and second-best performances.}
\label{tab:maw_quantitative}
\resizebox{0.65\linewidth}{!}{
\small
\begin{tabular}{lccc|ccc}
\toprule
\multirow{2}{*}{Model} 
& \multicolumn{3}{c}{WHDR $\downarrow$}
& \multicolumn{3}{c}{Si-MSE $\downarrow$} \\
\cmidrule(lr){2-4} \cmidrule(lr){5-7}
& Under & Over & Avg.
& Under & Over & Avg. \\
\midrule
Colorful~Diffuse~\cite{careagaColorful} & 43.35& 40.80& 42.08& 2.684& 2.250& 2.436 \\
Ordinal~Shading~\cite{careagaIntrinsic}     & 46.52 & 41.60 & 44.06 & 3.069 & 2.341 & 2.705 \\
Intrinsic~Diffusion~\cite{luo2024intrinsicdiffusion} 
& 38.92 & 38.00 & 38.46 & 6.596 & 5.504 & 6.000 \\ 
RGB-X~\cite{Zeng_2024} & \textcolor{blue}{22.21}& \textcolor{blue}{21.66}& \textcolor{blue}{21.94}& \textcolor{blue}{1.793} & \textcolor{blue}{1.495} & \textcolor{blue}{1.608} \\
Ours & \textcolor{red}{21.80}& \textcolor{red}{21.46}& \textcolor{red}{21.63}& \textcolor{red}{1.489} & \textcolor{red}{1.491} & \textcolor{red}{1.491} \\
\bottomrule
\end{tabular}}
\end{table}
\subsection{Performance Evaluation}
\label{sec:Performance Evaluation}
\paragraph{Albedo evaluation under varying exposures.}
We evaluate the estimated albedo from three complementary perspectives:
pixel-level consistency, visual fidelity, and quantitative accuracy.
First, to analyze the exposure-invariant property of the recovered albedo, Figure~\ref{fig:albedo_pixel_value} visualizes pixel-wise RGB values sampled along the red scanline under different exposure levels.
While the baseline model $\mathcal{M}_{\text{IID}}$ produces RGB values that fluctuate significantly with exposure, our method yields nearly identical responses across exposure levels, showing substantially improved albedo consistency across exposure levels.
Beyond this pixel-level analysis, Figure~\ref{fig:MSEC_albedo} presents a qualitative comparison of estimated albedo under diverse exposure conditions, showing that EA-IID better preserves intrinsic object colors while suppressing shading-related artifacts: 
the red boxes highlight regions where competing methods leak shadows and illumination changes into the albedo, whereas the green boxes mark regions where our method recovers clearer object colors and finer structural details.
Figure~\ref{fig:MAW_vis} further visualizes albedo estimation results on the MAW dataset under extreme exposure conditions, where EA-IID consistently produces more stable and exposure-robust representations than prior methods across both under- and over-exposed inputs.
Finally, we quantify these observations using WHDR, which measures the consistency of relative reflectance estimation, and Si-MSE, which measures the scale-invariant similarity between the predicted and ground-truth albedo.
As reported in Table~\ref{tab:maw_quantitative}, EA-IID achieves the best overall performance across both metrics under under- and over-exposed conditions. 
Compared with RGB-X, EA-IID reduces the average Si-MSE by 7.3\% and lowers WHDR from 21.94 to 21.63.
These results support the effectiveness of cross-exposure albedo consistency for improving intrinsic decomposition under exposure variation.

\begin{figure*}[t!]
    \centering
    \includegraphics[width=\linewidth]{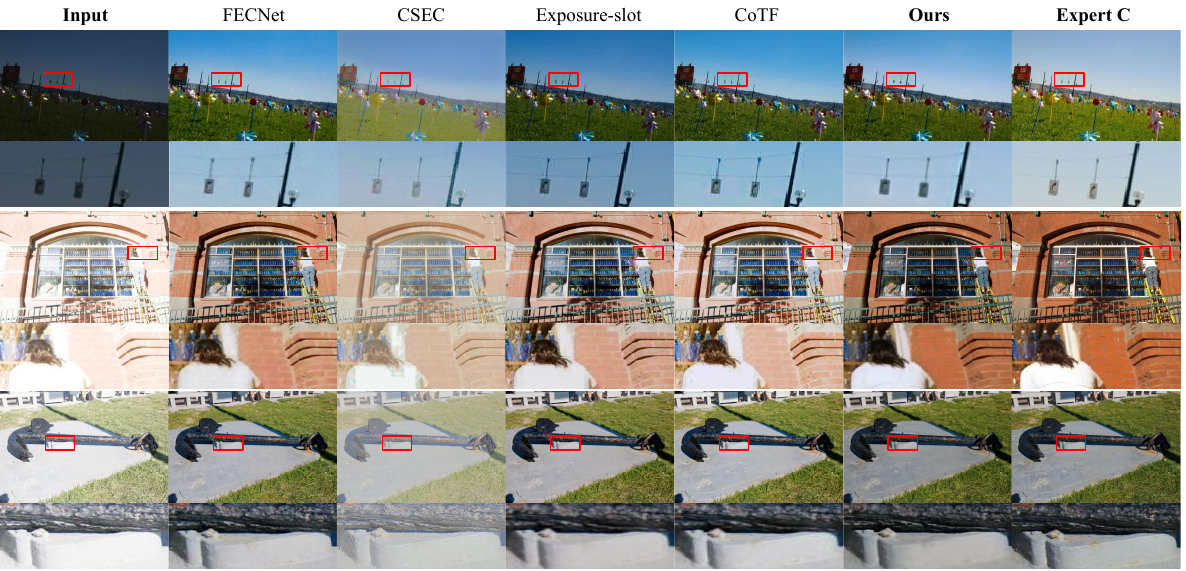}
    \caption{\textbf{Qualitative comparison of exposure correction on the MSEC dataset.}
    Comparison with FECNet~\cite{huang2022deep}, CSEC~\cite{li2024color}, Exposure-slot~\cite{jung2025exposure}, and CoTF~\cite{li2024cotf} across three scenes under varying exposure conditions. Expert C serves as the ground truth.}
    \label{fig:MSEC_correction}
\end{figure*}
\begin{table*}[t]
\centering
\caption{\textbf{Quantitative comparison on SICE~\cite{Cai2018deep} 
and MSEC~\cite{afifi2021learning} datasets.} PSNR / SSIM are reported 
for under-exposed (Under), over-exposed (Over), and their average (Avg.) 
conditions. {\color{red}Red} and {\color{blue}blue} indicate 
the best and second-best performance, respectively.}
\label{tab:comparison}
\resizebox{\textwidth}{!}{
\small
\begin{tabular}{l | ccc | ccc}
\toprule
\multirow{2}{*}{Model}
  & \multicolumn{3}{c|}{SICE~\cite{Cai2018deep}}
  & \multicolumn{3}{c}{MSEC~\cite{afifi2021learning}} \\
\cmidrule(lr){2-4} \cmidrule(lr){5-7}
 & Under & Over & Avg. & Under & Over & Avg. \\
\midrule
CLAHE~\cite{zuiderveld1994contrast}   & 12.69 / 0.5037 & 10.21 / 0.4878 & 11.45 / 0.4942 & 16.77 / 0.6211 & 14.45 / 0.5842 & 15.38 / 0.5990 \\
RetinexNet~\cite{wei2018deep}         & 12.94 / 0.5171 & 12.87 / 0.5252 & 12.90 / 0.5212 & 12.13 / 0.6209 & 10.47 / 0.5953 & 11.14 / 0.6048 \\
ZeroDCE~\cite{guo2020zero}            & 16.92 / 0.6330 &  7.11 / 0.4292 & 12.02 / 0.5311 & 14.55 / 0.5887 & 10.40 / 0.5142 & 12.06 / 0.5441 \\
RUAS~\cite{liu2021ruas}               & 16.63 / 0.5589 &  4.54 / 0.3196 & 10.59 / 0.4393 & 13.43 / 0.6807 &  6.39 / 0.4655 &  9.20 / 0.5515 \\
SCI~\cite{ma2022toward}               & 17.86 / 0.6401 &  4.45 / 0.3629 & 12.49 / 0.5051 &  9.97 / 0.6681 &  5.84 / 0.5190 &  7.49 / 0.5786 \\
MSEC~\cite{afifi2021learning}         & 19.62 / 0.6512 & 17.59 / 0.6560 & 18.58 / 0.6536 & 20.52 / 0.8129 & 19.79 / 0.8156 & 20.08 / 0.8210 \\
LCDPNet~\cite{wang2022lcdp}           & 17.45 / 0.5622 & 17.04 / 0.6463 & 17.25 / 0.6043 & 22.35 / \textcolor{blue}{0.8650} & 22.17 / 0.8476 & 22.30 / 0.8552 \\
ECLNet~\cite{huang2022exposure}       & 22.05 / 0.6893 & 19.25 / 0.6872 & 20.65 / 0.6861 & 22.37 / 0.8566 & 22.70 / 0.8673 & 22.57 / 0.8631 \\
FECNet~\cite{huang2022deep}           & 22.01 / 0.6737 & 19.91 / 0.6961 & 20.96 / 0.6849 & 22.96 / 0.8598 & 23.22 / 0.8748 & 23.12 / 0.8688 \\
DRBN-ENC~\cite{Yang_2020_CVPR}        & 21.89 / 0.7071 & 19.09 / 0.7229 & 20.49 / 0.7150 & 22.72 / 0.8590 & 22.11 / 0.8521 & 22.35 / 0.8530 \\
MSEC+DA~\cite{wang2023decoupling}     & 20.94 / \textcolor{blue}{0.7546} & 17.49 / 0.6640 & 19.22 / 0.7093 & 21.53 / 0.8590 & 21.55 / 0.8750 & 21.54 / 0.8670 \\
ECLNet+ERL~\cite{huang2023learning}   & 22.14 / 0.6908 & 19.47 / 0.6982 & 20.81 / 0.6945 & 22.90 / 0.8624 & 22.58 / 0.8676 & 22.70 / 0.8655 \\
PromptIR~\cite{potlapalli2023promptir}& 22.51 / 0.6955 & 19.29 / 0.6849 & 20.90 / 0.6902 & 15.80 / 0.7391 & 16.73 / 0.7852 & 16.36 / 0.7668 \\
CSEC~\cite{li2024color}               & 20.79 / 0.7031 & 20.02 / 0.7093 & 20.41 / 0.7062 & 22.18 / 0.8502 & 22.69 / 0.8662 & 22.73 / 0.8638 \\
Exposure-slot~\cite{jung2025exposure} & \textcolor{red}{23.85} / 0.7092 & \textcolor{blue}{21.77} / \textcolor{blue}{0.7375} & \textcolor{blue}{22.81} / \textcolor{blue}{0.7239} & \textcolor{blue}{23.09} / 0.8601 & \textcolor{blue}{23.24} / \textcolor{blue}{0.8762} & \textcolor{blue}{23.18} / \textcolor{blue}{0.8697} \\
\midrule
EA-IID~(Ours) & \textcolor{blue}{23.75} / \textcolor{red}{0.8984} & \textcolor{red}{22.09} / \textcolor{red}{0.7605} & \textcolor{red}{22.92} / \textcolor{red}{0.8295} & \textcolor{red}{24.40} / \textcolor{red}{0.9041} & \textcolor{red}{24.05} / \textcolor{red}{0.9071} & \textcolor{red}{24.22} / \textcolor{red}{0.9056} \\
\bottomrule
\end{tabular}
}
\end{table*}
\paragraph{Qualitative and quantitative comparison of exposure correction models.}
Figure~\ref{fig:MSEC_correction} presents qualitative comparisons of exposure correction results on the MSEC dataset.
The proposed EA-IID produces more stable reconstruction results while preserving natural color appearance under challenging exposure conditions.
In particular, the regions highlighted by the red boxes clearly illustrate the differences among exposure correction methods.
Compared with existing approaches, EA-IID better preserves scene details and color consistency, avoiding the over-enhancement, color distortion, or detail degradation observed in competing methods.
Table~\ref{tab:comparison} reports quantitative comparisons on the SICE~\cite{Cai2018deep} and MSEC~\cite{afifi2021learning} datasets in terms of PSNR and SSIM.
The proposed EA-IID achieves the best performance on the MSEC dataset, obtaining an average PSNR of 24.22 dB and SSIM of 0.9056.
EA-IID achieves the best average PSNR and SSIM on both SICE and MSEC, while remaining competitive across individual under- and over-exposure conditions.
Compared with recent state-of-the-art methods such as Exposure-slot~\cite{jung2025exposure}, FECNet~\cite{huang2022deep}, and ECLNet+ERL~\cite{huang2023learning}, the proposed method demonstrates superior exposure correction performance while maintaining stable intrinsic decomposition under varying exposure conditions.
These results indicate that the proposed method successfully achieves exposure-aware intrinsic decomposition while simultaneously improving exposure correction quality.

\begin{table}[t!]
\centering
\caption{\textbf{Ablation study on supervision components.}
We analyze the contribution of albedo supervision, exposure consistency,
and shading reconstruction. {\color{red}Red} and {\color{blue}blue} indicate the best and second-best performance, respectively.}
\label{tab:ablation_loss}
\small
\resizebox{0.65\linewidth}{!}{
\begin{tabular}{l|cc|ccccc}
\toprule
& WHDR(\%)~$\downarrow$
& Si-MSE(\%)~$\downarrow$
& PSNR~$\uparrow$
& SSIM~$\uparrow$
& LPIPS~$\downarrow$ \\
\midrule

w/o $\mathcal{L}_{\text{alb}}$ & 31.05 & 4.41 & \textcolor{blue}{21.77} & \textcolor{blue}{0.8450} & \textcolor{blue}{0.1954} \\
w/o $\mathcal{L}_{\text{alb}}^{\text{cons}}$ & 24.64 & \textcolor{blue}{1.59} & 20.82& 0.8157 & 0.2190\\
w/o $\mathcal{L}_{\text{shd}}^{\text{cons}}$ & 22.81 & 1.66 & 20.78& 0.8200& 0.2218\\
w/o $\mathcal{L}_{\text{recon}}$ & \textcolor{blue}{22.15} & 1.67 & 12.09 & 0.5843& 0.4612 \\
EA-IID (Ours) & \textcolor{red}{21.63} & \textcolor{red}{1.49} & \textcolor{red}{24.22} & \textcolor{red}{0.9056} & \textcolor{red}{0.1582} \\
\bottomrule
\end{tabular}}
\end{table}

\subsection{Ablation Study}
\label{sec:ablation}
Table~\ref{tab:ablation_loss} analyzes the contribution of each supervision component in EA-IID. 
In our framework, the four losses are designed to play distinct roles: 
$\mathcal{L}_{\mathrm{recon}}$ drives shading estimation through image reconstruction, $\mathcal{L}_{\mathrm{alb}}$ anchors the albedo
prediction to a pseudo-albedo prior, and the consistency terms $\mathcal{L}_{\mathrm{alb}}^{\mathrm{cons}}$ and $\mathcal{L}_{\mathrm{shd}}^{\mathrm{cons}}$ enforce exposure invariance across bracketed inputs. We assess each role from two complementary angles:
exposure correction quality (PSNR, SSIM, LPIPS) and intrinsic decomposition quality (WHDR, Si-MSE).
%
Removing $\mathcal{L}_{\mathrm{alb}}$ substantially degrades intrinsic decomposition quality, increasing WHDR from 21.63 to 31.05 and Si-MSE from 1.49 to 4.41, while causing a comparatively smaller drop in reconstruction quality.
Although the reconstruction quality remains relatively stable compared with other variants, the intrinsic decomposition accuracy noticeably deteriorates.
This suggests that the pseudo-albedo supervision mainly serves as a soft structural prior that stabilizes intrinsic estimation rather than directly improving reconstruction fidelity.
In contrast, removing either $\mathcal{L}_{\mathrm{alb}}^\text{cons}$ or $\mathcal{L}_{\mathrm{\;shd}}^\text{cons}$ consistently degrades both intrinsic decomposition and exposure correction performance.
Both variants show lower PSNR and SSIM together with increased LPIPS, indicating reduced structural consistency and perceptual quality in the restored images.
At the same time, WHDR and Si-MSE also increase compared with the full model, confirming that the proposed consistency regularization improves exposure-invariant intrinsic decomposition across varying exposure conditions.
Among all components, $\mathcal{L}_{\mathrm{recon}}$ has the largest impact on restoration quality.
Without reconstruction supervision, PSNR dramatically drops from 24.22 dB to 12.09 dB, while SSIM decreases to 0.5843 and LPIPS significantly increases to 0.4612.
These results show that reconstruction supervision is critical for accurate exposure correction.
Overall, EA-IID achieves the best performance across all metrics, demonstrating that the proposed supervision components jointly contribute to stable exposure-invariant intrinsic decomposition and high-quality exposure correction.
\begin{table}[t!]
\centering
\caption{\textbf{Module ablation study.} 
Ablation of CFB, LB, and GB on both intrinsic decomposition 
(WHDR, Si-MSE) and exposure correction (PSNR, SSIM) metrics, 
confirming the complementary contribution of each module.}
\label{tab:module_ablation}
\small
\resizebox{0.8\linewidth}{!}{
\begin{tabular}{l|cc|ccc|ccc}
\toprule
\multirow{2}{*}{Model} 
& \multicolumn{2}{c|}{Intrinsic Decomposition}
& \multicolumn{3}{c|}{PSNR $\uparrow$}
& \multicolumn{3}{c}{SSIM $\uparrow$} \\
\cmidrule(lr){2-3} \cmidrule(lr){4-6} \cmidrule(lr){7-9}
& WHDR(\%) $\downarrow$ & Si-MSE(\%) $\downarrow$
& Under & Over & Avg.
& Under & Over & Avg. \\
\midrule
w/o CFB$^{\dagger}$
& 22.55 & 1.493
& 22.69 & \textcolor{blue}{22.47} & \textcolor{blue}{22.63}
& 0.8554 & 0.8577 & 0.8588 \\ \midrule 
w/o LB
& 21.63 & 1.491
& 15.16 & 15.10 & 15.13
& 0.6366 & 0.6399 & 0.6383 \\
w/o GB
& 21.63 & 1.491
& \textcolor{blue}{22.75} & 22.15 & 22.52
& \textcolor{blue}{0.8603} & \textcolor{blue}{0.8605} & \textcolor{blue}{0.8625} \\
\midrule
Ours
& \textcolor{red}{21.63} & \textcolor{red}{1.491}
& \textcolor{red}{24.40} & \textcolor{red}{24.05} & \textcolor{red}{24.22}
& \textcolor{red}{0.9041} & \textcolor{red}{0.9071} & \textcolor{red}{0.9056} \\
\bottomrule
\end{tabular}}
\vspace{-0.5em}
\begin{flushleft}
{\footnotesize $^{\dagger}$: Conventional U-Net skip connections.}
\end{flushleft}
\vspace{-1em}

\end{table}

\begin{figure}[t!]
    \centering
    \includegraphics[width=\linewidth]{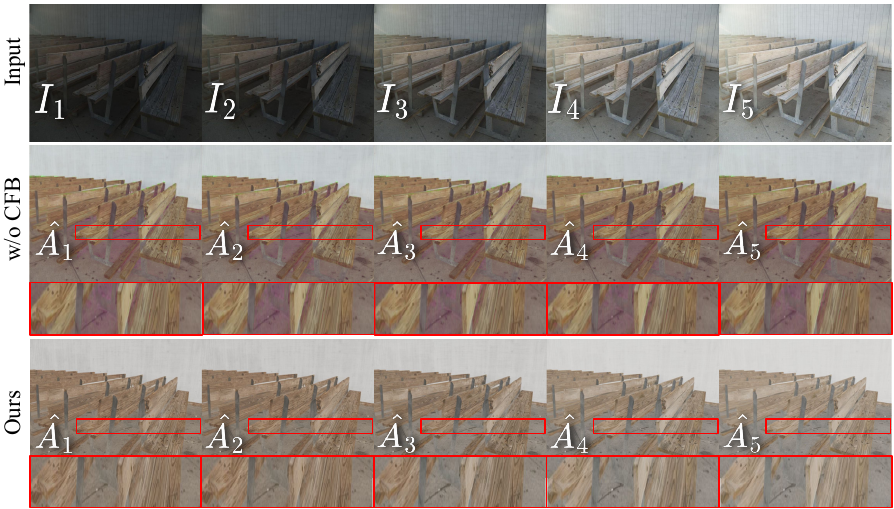}
    \caption{\textbf{Qualitative comparison of estimated albedo with and without the Common Feature Block (CFB) on the MSEC dataset.}
    Without CFB, the estimated albedo varies with exposure due to leakage through skip connections (highlighted in red boxes), whereas our full model produces consistent albedo representations across varying exposure levels.}
    \label{fig:CFB_visual}
\end{figure}

\paragraph{Module ablation study.}
Table~\ref{tab:module_ablation} presents an ablation study on the three architectural components of EA-IID, evaluated along two axes: intrinsic decomposition (WHDR, Si-MSE) and exposure correction (PSNR, SSIM).
Replacing the CFB with conventional U-Net skip connections degrades both axes.
Without CFB, exposure-dependent encoder features can propagate through the skip connections into the albedo decoder, resulting in less consistent albedo predictions across exposures (See Figure~\ref{fig:CFB_visual}).
In particular, the red-boxed regions clearly show that conventional skip connections allow exposure-dependent appearance cues to leak into the estimated albedo, resulting in inconsistent color representations across different exposure levels.
In contrast, EA-IID effectively suppresses such leakage and produces more consistent albedo estimates while better preserving the intrinsic scene colors.
This degradation is reflected by the higher WHDR and lower PSNR/SSIM observed when CFB is removed.
In contrast, removing the Global Branch (GB) or the Local Branch (LB) sharply degrades exposure correction while leaving the intrinsic decomposition metrics unchanged.
Removing GB reduces the average PSNR from 24.22 to 22.52 dB, demonstrating the contribution of global color and exposure calibration to exposure correction.
The larger degradation observed without LB suggests that modeling spatially varying residuals is particularly important for accurate exposure correction.
%
%
As expected, removing GB or LB does not change WHDR or Si-MSE because these modules operate only in the shading branch and the albedo prediction is detached during reconstruction. This architectural separation allows the shading modules to improve exposure correction without directly altering the estimated albedo.
Overall, the three modules play complementary roles: CFB improves cross-exposure albedo consistency, while GB and LB contribute to exposure correction through global and local shading calibration, respectively.

\section{Conclusion}
This paper present EA-IID, an exposure-aware intrinsic decomposition framework for exposure correction. 
EA-IID learns exposure-consistent albedo across multiple exposure brackets and calibrates exposure-dependent input shading toward a canonical target.
Using uncertainty-aware pseudo-albedo supervision and cross-exposure consistency, EA-IID learns consistent albedo representations without requiring ground-truth albedo annotations, while requiring only a single image at inference time.
Experiments on intrinsic decomposition and exposure correction benchmarks demonstrate improved albedo stability under exposure variation and competitive single-image correction performance.
These results demonstrate the benefit of explicitly incorporating intrinsic decomposition into exposure correction, with future extensions toward saturation-aware decomposition and richer intrinsic representations.

\section*{Acknowledgements}
This research was supported by the grants of IITP (the Advanced GPU Utilization Support Program, No. RS-2024-00430997, No. RS-2024-00426853), NRF (No. RS-2025-24803335), MOE (No. RS-2025-25441317), SGM (2026-ANCHOR-01-020-04), the KIST Institutional Program (Project No. 26E0052), the Basic Science Research Program (No. RS-2021-NR060140), and KISA (No. RS-2026-25530576) funded by Korea.

\bibliography{egbib}

@String(IJCV  = {Int. J. Comput. Vis.})

@String(CVPR  = {IEEE Conf. Comput. Vis. Pattern Recog.})

@String(ICCV  = {Int. Conf. Comput. Vis.})

@String(ECCV  = {Eur. Conf. Comput. Vis.})

@String(NeurIPS = {Adv. Neural Inform. Process. Syst.})

@String(BMVC  = {Brit. Mach. Vis. Conf.})

@String(AAAI  = {AAAI})

@String(TOG   = {ACM Trans. Graph.})

@String(TIP   = {IEEE Trans. Image Process.})

@String(CGF   = {Comput. Graph. Forum})

@String(IJCV  = {IJCV})

@String(CVPR  = {CVPR})

@String(ICCV  = {ICCV})

@String(ECCV  = {ECCV})

@String(NeurIPS = {NeurIPS})

@String(BMVC  =	{BMVC})

@String(TOG   = {ACM TOG})

@String(TIP   = {IEEE TIP})

@article{land1977retinex,
  title={The retinex theory of color vision},
  author={Land, Edwin H},
  journal={Scientific american},
  year={1977}
}

@inproceedings{grosse2009ground,
  title={Ground truth dataset and baseline evaluations for intrinsic image algorithms},
  author={Grosse, Roger and Johnson, Micah K and Adelson, Edward H and Freeman, William T},
  booktitle={ICCV},
  year={2009}
}

@article{bell2014intrinsic,
  title={Intrinsic images in the wild},
  author={Bell, Sean and Bala, Kavita and Snavely, Noah},
  journal={ACM TOG},
  year={2014},
}

@inproceedings{kovacs2017shading,
  title={Shading annotations in the wild},
  author={Kovacs, Balazs and Bell, Sean and Snavely, Noah and Bala, Kavita},
  booktitle={CVPR},
  year={2017}
}

@inproceedings{narihira2015direct,
  title={Direct intrinsics: Learning albedo-shading decomposition by convolutional regression},
  author={Narihira, Takuya and Maire, Michael and Yu, Stella X},
  booktitle={ICCV},
  year={2015}
}

@inproceedings{li2018learning,
  title={Learning intrinsic image decomposition from watching the world},
  author={Li, Zhengqi and Snavely, Noah},
  booktitle={CVPR},
  year={2018}
}

@inproceedings{li2018cgintrinsics,
  title={Cgintrinsics: Better intrinsic image decomposition through physically-based rendering},
  author={Li, Zhengqi and Snavely, Noah},
  booktitle={ECCV},
  year={2018}
}

@article{careaga2023intrinsic,
  title={Intrinsic image decomposition via ordinal shading},
  author={Careaga, Chris and Aksoy, Ya{\u{g}}{\i}z},
  journal={ACM TOG},
  year={2023}
}

@article{garces2022survey,
  title={A survey on intrinsic images: Delving deep into lambert and beyond},
  author={Garces, Elena and Rodriguez-Pardo, Carlos and Casas, Dan and Lopez-Moreno, Jorge},
  journal={IJCV},
  year={2022}
}

@inproceedings{guo2020zero,
  title={Zero-reference deep curve estimation for low-light image enhancement},
  author={Guo, Chunle and Li, Chongyi and Guo, Jichang and Loy, Chen Change and Hou, Junhui and Kwong, Sam and Cong, Runmin},
  booktitle={CVPR},
  year={2020}
}

@incollection{levin2004colorization,
  title={Colorization using optimization},
  author={Levin, Anat and Lischinski, Dani and Weiss, Yair},
  booktitle={ACM SIGGRAPH},
  year={2004}
}

@article{careaga2024colorful,
  title={Colorful diffuse intrinsic image decomposition in the wild},
  author={Careaga, Chris and Aksoy, Ya{\u{g}}{\i}z},
  journal={ACM TOG},
  year={2024}
}

@article{lettry2018unsupervised,
  title={Unsupervised deep single-image intrinsic decomposition using illumination-varying image sequences},
  author={Lettry, Louis and Vanhoey, Kenneth and Van Gool, Luc},
  journal={CGF},
  year={2018}
}

@article{bousseau2009user,
  title={User-assisted intrinsic images},
  author={Bousseau, Adrien and Paris, Sylvain and Durand, Fr{\'e}do},
  journal={ACM TOG},
  year={2009},
}

@inproceedings{luo2024intrinsicdiffusion,
  title={Intrinsicdiffusion: Joint intrinsic layers from latent diffusion models},
  author={Luo, Jundan and Ceylan, Duygu and Yoon, Jae Shin and Zhao, Nanxuan and Philip, Julien and Fr{\"u}hst{\"u}ck, Anna and Li, Wenbin and Richardt, Christian and Wang, Tuanfeng},
  booktitle={ACM SIGGRAPH},
  year={2024}
}

@inproceedings{Zeng_2024,
   title={RGB↔X: Image decomposition and synthesis using material- and lighting-aware diffusion models},
   author={Zeng, Zheng and Deschaintre, Valentin and Georgiev, Iliyan and Hold-Geoffroy, Yannick and Hu, Yiwei and Luan, Fujun and Yan, Ling-Qi and Hašan, Miloš},
   booktitle={ACM SIGGRAPH},
   year={2024},
}

@article{barron2014shape,
  title={Shape, illumination, and reflectance from shading},
  author={Barron, Jonathan T and Malik, Jitendra},
  journal={ACM TPAMI},
  year={2014}
}

@inproceedings{chen2013simple,
  title={A simple model for intrinsic image decomposition with depth cues},
  author={Chen, Qifeng and Koltun, Vladlen},
  booktitle={CVPR},
  year={2013}
}

@inproceedings{shi2017learning,
  title={Learning non-lambertian object intrinsics across shapenet categories},
  author={Shi, Jian and Dong, Yue and Su, Hao and Yu, Stella X},
  booktitle={CVPR},
  year={2017}
}

@inproceedings{wei2018deep,
  title={Deep Retinex Decomposition for Low-Light Enhancement},
  author={Wei, Chen and Wang, Wenjing and Yang, Wenhan and Liu, Jiaying},
  booktitle={BMVC},
  year={2018}
}

@article{reinhard2023photographic,
  title={Photographic tone reproduction for digital images},
  author={Reinhard, Erik and Stark, Michael and Shirley, Peter and Ferwerda, James},
  journal={ACM TOG},
  year={2002}
}

@inproceedings{poynton1998rehabilitation,
  title={Rehabilitation of gamma},
  author={Poynton, Charles A},
  booktitle={SPIE},
  year={1998}
}

@article{pizer1987adaptive,
  title={Adaptive histogram equalization and its variations},
  author={Pizer, Stephen M and Amburn, E Philip and Austin, John D and Cromartie, Robert and Geselowitz, Ari and Greer, Trey and ter Haar Romeny, Bart and Zimmerman, John B and Zuiderveld, Karel},
  journal={CVGIP},
  year={1987}
}

@incollection{zuiderveld1994contrast,
  title={Contrast limited adaptive histogram equalization},
  author={Zuiderveld, Karel},
  booktitle={Graphics Gems IV},
  year={1994}
}

@inproceedings{eyiokur2022exposure,
  title={Exposure correction model to enhance image quality},
  author={Eyiokur, F and Yaman, Dogucan and Ekenel, Hazim Kemal and Waibel, Alexander},
  booktitle={CVPR},
  year={2022}
}

@inproceedings{li2024color,
  title={Color shift estimation-and-correction for image enhancement},
  author={Li, Yiyu and Xu, Ke and Hancke, Gerhard Petrus and Lau, Rynson WH},
  booktitle={CVPR},
  year={2024}
}

@inproceedings{jung2025exposure,
  title={Exposure-slot: Exposure-centric representations learning with Slot-in-Slot Attention for Region-aware Exposure Correction},
  author={Jung, Donggoo and Kim, Daehyun and Wang, Guanghui and Kim, Tae Hyun},
  booktitle={CVPR},
  year={2025}
}

@inproceedings{wu2023measured,
  title={Measured albedo in the wild: Filling the gap in intrinsics evaluation},
  author={Wu, Jiaye and Chowdhury, Sanjoy and Shanmugaraja, Hariharmano and Jacobs, David and Sengupta, Soumyadip},
  booktitle={ICCP},
  year={2023},
}

@inproceedings{afifi2021learning,
  title={Learning multi-scale photo exposure correction},
  author={Afifi, Mahmoud and Derpanis, Konstantinos G and Ommer, Bjorn and Brown, Michael S},
  booktitle={CVPR},
  year={2021}
}

@inproceedings{potlapalli2023promptir,
  title={Promptir: Prompting for all-in-one image restoration},
  author={Potlapalli, Vaishnav and Zamir, Syed Waqas and Khan, Salman H and Shahbaz Khan, Fahad},
  booktitle={NeurIPS},
  year={2023}
}

@article{Cai2018deep,
title={Learning a Deep Single Image Contrast Enhancer from Multi-Exposure Images}, 
author={Cai, Jianrui and Gu, Shuhang and Zhang, Lei},
journal={TIP},
year={2018}, 
}

@inproceedings{huang2022exposure,
  title={Exposure normalization and compensation for multiple-exposure correction},
  author={Huang, Jie and Liu, Yajing and Fu, Xueyang and Zhou, Man and Wang, Yang and Zhao, Feng and Xiong, Zhiwei},
  booktitle={CVPR},
  year={2022}
}

@inproceedings{baslamisli2018cnn,
  title={CNN based learning using reflection and retinex models for intrinsic image decomposition},
  author={Baslamisli, Anil S and Le, Hoang-An and Gevers, Theo},
  booktitle={CVPR},
  year={2018}
}

@inproceedings{fan2018revisiting,
  title={Revisiting deep intrinsic image decompositions},
  author={Fan, Qingnan and Yang, Jiaolong and Hua, Gang and Chen, Baoquan and Wipf, David},
  booktitle={CVPR},
  year={2018}
}

@inproceedings{janner2017self,
  title={Self-supervised intrinsic image decomposition},
  author={Janner, Michael and Wu, Jiajun and Kulkarni, Tejas D and Yildirim, Ilker and Tenenbaum, Josh},
  booktitle={NeurIPS},
  year={2017}
}

@inproceedings{liu2021ruas,
title = {Retinex-inspired Unrolling with Cooperative Prior Architecture Search for Low-light Image Enhancement},
author = {Risheng, Liu and Long, Ma and Jiaao, Zhang and Xin, Fan and Zhongxuan, Luo},
booktitle = {CVPR},
year = {2021}
}

@inproceedings{wang2022lcdp,
title = {Local Color Distributions Prior for Image Enhancement},
author = {Haoyuan Wang and Ke Xu and Rynson W. H. Lau},
booktitle = {ECCV},
year = {2022}
}

@InProceedings{Yang_2020_CVPR,
author = {Yang, Wenhan and Wang, Shiqi and Fang, Yuming and Wang, Yue and Liu, Jiaying},
title = {From Fidelity to Perceptual Quality: A Semi-Supervised Approach for Low-Light Image Enhancement},
booktitle = {CVPR},
year = {2020}
}

@inproceedings{wang2023decoupling,
  title={Decoupling-and-aggregating for image exposure correction},
  author={Wang, Yang and Peng, Long and Li, Liang and Cao, Yang and Zha, Zheng-Jun},
  booktitle={CVPR},
  year={2023}
}

@inproceedings{huang2023learning,
  title={Learning sample relationship for exposure correction},
  author={Huang, Jie and Zhao, Feng and Zhou, Man and Xiao, Jie and Zheng, Naishan and Zheng, Kaiwen and Xiong, Zhiwei},
  booktitle={CVPR},
  year={2023}
}

@inproceedings{ma2022toward,
  title={Toward fast, flexible, and robust low-light image enhancement},
  author={Ma, Long and Ma, Tengyu and Liu, Risheng and Fan, Xin and Luo, Zhongxuan},
  booktitle={CVPR},
  year={2022}
}

@inproceedings{huang2022deep,
  title={Deep fourier-based exposure correction network with spatial-frequency interaction},
  author={Huang, Jie and Liu, Yajing and Zhao, Feng and Yan, Keyu and Zhang, Jinghao and Huang, Yukun and Zhou, Man and Xiong, Zhiwei},
  booktitle={ECVA},
  year={2022}
}

@inproceedings{liu2024recnet,
      title={Region-Aware Exposure Consistency Network for Mixed Exposure Correction}, 
      author={Jin Liu and Huiyuan Fu and Chuanming Wang and Huadong Ma},
      year={2024},
      booktitle = {AAAI}
}

@article{bell14intrinsic,
	author = "Sean Bell and Kavita Bala and Noah Snavely",
	title = "Intrinsic Images in the Wild",
	journal = "ACM TOG",
	year = "2014",
}

@ARTICLE{careagaIntrinsic,
 author={Chris Careaga and Ya\u{g}{\i}z Aksoy},
 title={Intrinsic Image Decomposition via Ordinal Shading},
 journal={ACM TOG},
 year={2023},
}

@ARTICLE{careagaColorful,
 author={Chris Careaga and Ya\u{g}{\i}z Aksoy},
 title={Colorful Diffuse Intrinsic Image Decomposition in the Wild},
 journal={ACM TOG},
 year={2024}
}

@InProceedings{li2024cotf,
    title     = {Real-Time Exposure Correction via Collaborative Transformations and Adaptive Sampling},
    author    = {Ziwen Lis},
    booktitle = {CVPR},
    year      = {2024}
}
\end{document}